\documentclass[lettersize,journal]{IEEEtran}

\usepackage{amsthm}

\newtheorem{theorem}{Theorem}
\newtheorem{assumption}{Assumption}

\newtheorem{Lemma}[theorem]{Lemma}
\newtheorem{corollary}[theorem]{Corollary}

\usepackage{algorithmic}
\usepackage[ruled,vlined]{algorithm2e}
\usepackage{amsmath,amssymb,amsfonts}
\usepackage{bm}
\usepackage{booktabs}
\usepackage{censor}
\usepackage{cite} 
\usepackage{color}
\usepackage[table]{xcolor}
\usepackage{comment}
\usepackage{epsfig}
\usepackage{fancyhdr}
\usepackage{float}
\usepackage{gensymb}
\usepackage{graphics}
\usepackage{graphicx}
\usepackage[hidelinks]{hyperref} 
\usepackage{mathptmx}
\usepackage{mathrsfs}
\usepackage{makecell}
\usepackage{soul}
\usepackage{textcomp}
\usepackage{tikz}
\usepackage{times}
\usepackage{multirow}
\usepackage[dvipsnames]{xcolor} 
\usepackage{url}

\definecolor{lightblue}{RGB}{173,216,230}
\definecolor{lightpink}{RGB}{255, 204, 204}

\begin{document}

\title{Configuration Control of Underactuated Soft Manipulators Using Discrete Elastic Rod Dynamics}

\newif\ifreview
\reviewfalse

\ifreview
\author{
    \censor{Beibei Liu}$^{1}$, \censor{Akua K. Dickson}$^{1}$, \censor{Andrew P. Sabelhaus}$^{1,2}$%
    \thanks{$^{1}$\censor{Beibei Liu, Akua K. Dickson and Andrew P. Sabelhaus} are with the \xblackout{Division of Systems Engineering, Boston University, Boston MA, USA}.
            \censor{{\tt\small \{liubb, akuad\}@bu.edu}}}%
    \thanks{$^{2}$\censor{Andrew P. Sabelhaus} is with the \xblackout{Department of Mechanical Engineering, Boston University, Boston MA, USA}.
            \censor{{\tt\small \{asabelha\}@bu.edu}}}%
}
\else
\author{Beibei Liu$^{1}$, Akua K. Dickson$^{1}$, Andrew P. Sabelhaus$^{1,2}$
\thanks{$^{1}$Beibei Liu, Akua K. Dickson and Andrew P. Sabelhaus are with the Division of Systems Engineering, Boston University, Boston MA, USA.
        {\tt\small \{liubb, akuad\}@bu.edu}}%
\thanks{$^{2}$ Andrew P. Sabelhaus is with the Department of Mechanical Engineering, Boston University, Boston MA, USA.
        {\tt\small \{asabelha\}@bu.edu}}%
\thanks{This work has been submitted to the IEEE for possible publication. Copyright may be transferred without notice, after which this version may no longer be accessible.}
}
\fi


\maketitle

\begin{abstract}
Soft robots are highly deformable and compliant to external loading, making accurate modeling and control challenging. Many existing control-oriented models rely on the piecewise constant curvature (PCC) assumption to reduce computational complexity. However, most soft robots operate under non-PCC loading, e.g. gravity. Higher-fidelity approaches, such as Cosserat rod models, can capture these deformations but often require computationally intensive numerical solutions. To address this trade-off, this paper proposes a loading-aware modeling and control framework for underactuated soft robots based on the Discrete Elastic Rod (DER) formulation. The proposed framework explicitly incorporates external loads into the DER dynamics while retaining a low-dimensional actuation mapping. Based on this formulation, we develop a feedforward controller for the loaded equilibrium regulation and a feedback controller for compensating residual configuration errors. Experimental validation on a two-segment pneumatic soft robot demonstrates that the proposed feedforward controller achieves mean position errors below 1 cm in configurations where PCC-based control exhibits substantial errors. Incorporating feedback further reduces steady-state errors across all four tested configurations, with improvements of up to 48.3$\%$. To the best of our knowledge, this is the first DER-based feedback control framework with theoretical stability guarantees for full-configuration regulation of underactuated soft manipulators under external loading.
\end{abstract}


\section{Introduction}
Soft robots have advanced rapidly in recent years, showing significant potential for safety-critical and contact-rich applications due to their inherent compliance and adaptability \cite{vasicSafetyIssuesHumanrobot2013, Laschi2016Soft, Sanan2011Physical, dickson2025safe}. 
However, these same properties introduce fundamental challenges in modeling and control. 
One challenge is underactuation, as soft robots usually possess high-dimensional configuration spaces due to their continuous deformable structures \cite{Manti2015Underactuated, pustina2022Underactuated}, but practical systems are typically driven by a limited number of actuators. A control-oriented model therefore needs to relate these limited actuator inputs to the high-dimensional robot dynamics.

Another challenge is maintaining model fidelity while remaining computationally tractable, particularly when capturing varying deformations under external loading in real time. Gravity is an important and ubiquitous example, as it acts on almost all soft robotic systems as a configuration-dependent distributed load and can cause non-uniform bending, thereby affecting motion and configuration control \cite{Lai2026GravityCompensation, olson2020euler}. 
These considerations motivate a control-oriented model that simultaneously provides sufficient fidelity under external loads, compatibility with underactuation, and computational efficiency.

\begin{figure}[t]
\centerline{\includegraphics[width=1\linewidth]{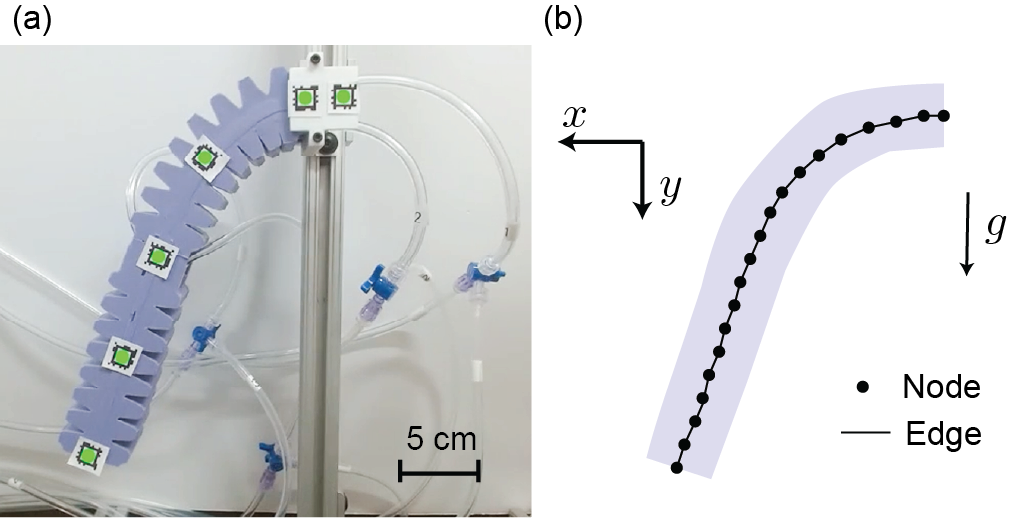}}
\caption{Physical soft robot and its Discrete Elastic Rod (DER) representation under external loading, e.g. gravity. (a) A two-segment pneumatic soft robot exhibiting nonuniform bending under gravitational loading. (b) Corresponding DER representation, in which the deformable backbone is discretized into nodes (black dots) connected by elastic edges (black lines). The DER model captures the robot configuration without imposing a constant-curvature constraint.}
\label{Fig: intro plot}
\vspace{-0.3cm}
\end{figure}

\subsection{Modeling and Control of Soft Robots under External Loads}

Existing dynamic models for soft robotic manipulators do not fully 
satisfy all of these criteria. Some studies consider sufficiently 
stiff continuum robots for which deformation induced by external 
loads, such as gravity, may be negligible. In such cases, these 
loads can be reasonably omitted from the model 
\cite{Xu2008ForceSensing}. High-fidelity continuum models, such as 
Cosserat rod and strain-based formulations, explicitly incorporate 
external loads and can accurately capture the resulting nonuniform 
deformation 
\cite{Luo2025CosserateExternalLoad, roshanfar2023cosseratActuationModeling, Doroudchi2021Cosserat1, Renda2024Cosserat2, Jones2009Cosserat3}. 
They have also been applied to configuration control of soft 
manipulators \cite{Doroudchi2023CosseratConfigurationController}. 
Reduced-order formulations derived from Cosserat rod theory, 
including Piecewise Constant Strain (PCS) models 
\cite{Renda2018PCS} and Geometric Variable Strain (GVS) models 
\cite{Renda2020GVS}, similarly accommodate external loading within 
their continuum-mechanics formulation. However, the numerical 
solution procedures associated with these formulations can be 
computationally intensive, potentially limiting real-time 
performance \cite{Gazzola2018CosseratInverse1}. In addition to this 
computational complexity, mapping actuator inputs to distributed 
forces generally requires actuator-specific modeling 
\cite{Renda2017CosseratRodActuationModeling, Thuruthel2020CosseratControl}, 
introducing additional complexity when integrating actuation into 
the dynamics. Although Cosserat rod-based configuration tracking 
has been experimentally demonstrated 
\cite{Doroudchi2023CosseratConfigurationController}, its stability 
analysis assumes the realization of the desired distributed 
forces and moments without explicitly accounting for the 
limitations imposed by finite-dimensional actuation.

In contrast, reduced-order approaches such as Piecewise Constant 
Curvature (PCC) models provide computationally efficient 
representations by constraining the robot geometry to a 
low-dimensional configuration space 
\cite{Santina2020PCCPlannar, Santina2020ImprovedPCC, webster2010PCCReview}. 
However, representing actuation and external loads in this reduced 
configuration space typically relies on an assumed relationship 
between the continuum robot and its equivalent rigid-link 
representation \cite{Jensen2022DynamicModel, Sanders2023TrajGen}. 
Although PCC-based dynamic controllers have incorporated 
gravitational effects through reduced-order rigid-body-equivalent 
dynamics and demonstrated three-dimensional configuration 
regulation using feedback control \cite{Satina20193DPCC}, the 
underlying constant-curvature assumption limits their ability to 
represent spatially varying curvature induced by external loading. 
This limitation is particularly evident under significant 
gravitational loading 
\cite{Toshimitsu2021morePCC, Trivedi2008ExactModel}. 
Consequently, developing a control-oriented model that captures 
nonuniform deformation under external loads while 
maintaining computational efficiency and actuation compatibility 
remains an open challenge.

\subsection{DER-Based Control of Soft Robots}

An intermediate modeling representation could bridge this gap. Discrete Elastic Rod (DER) models naturally occupy this middle ground by representing slender
deformable structures using a finite set of discrete nodes
and edges, with elastic energies associated with stretching, bending, and twisting derived through discrete differential geometry \cite{jawed2018primer, Bergou2008DER}. The resulting model retains sufficient spatial resolution to describe varying deformation and allows external forces to be explicitly applied at discrete nodes, while remaining more computationally tractable using ODE than PDE-based high-fidelity continuum formulations \cite{Choi2024DisMech}. These properties make DER particularly suitable for modeling soft robots under distributed external loading.

Existing DER formulations in soft robotics have primarily been developed to accurately simulate deformation and contact \cite{Choi2024DisMech, lahoti2025DisMechNet, choi2021implicit, Radha2026MAT-DiSMech}. When DER models have been applied to control of physical soft robots, actuation is often represented through prescribed deformation variables, such as intrinsic curvature \cite{Huang2022DERCloseLoopMotion,huang2020DERmodeling, Nathaile2019DERPlannar}. Connecting these model-level deformation inputs to physically realizable actuator commands therefore requires additional approximations.

Related efforts have explored state estimation and control using discrete rod models derived from classical continuum rod theory. These include full-state estimation using a three-dimensional discrete rod model \cite{Gaston2026DERObserver} and task-space control of underactuated continuum robots via input-output feedback linearization \cite{Rucker2022DERTaskSpaceControl}. 

In contrast, the present work focuses on configuration regulation using a discrete differential geometry (DDG)-based DER formulation. Rather than regulating selected task-space outputs, we seek to stabilize a feasible desired configuration of the entire rod under its nonlinear dynamics.

\subsection{Contributions of This Work}

Building on a recent work \cite{liu2026trajGen}, in this work, we propose an actuation-aware DER framework for configuration control under external loads. The proposed formulation maps limited actuator inputs into the high-dimensional DER dynamics while explicitly incorporating external loads. By formulating the controller around the loaded equilibrium, we develop a model-based feedback controller for configuration regulation and establish its stability. We further experimentally evaluate the framework on an underactuated soft robotic platform, where gravity-induced non-uniform deformation provides a representative case in which the limitations of reduced-order PCC modeling become apparent.

The main contributions of this work are:
\begin{itemize}
\item An DER model with underactuation and external loading.
\item A model-based feedforward and feedback controller for 
configuration regulation with theoretical stability analysis.
\item Experimental validation of the proposed framework and 
demonstration of PCC limitations under gravitational loading.
\end{itemize}

\section{DER-Based Modeling and Configuration Control under Gravity}

In this section, we first introduce the actuation-aware DER model proposed in \cite{liu2026trajGen}. We then extend this formulation to account for external loads and develop a closed-loop control framework, followed by a stability analysis of the resulting system.

\subsection{DER Dynamics Model}
\begin{figure}[t]
\centerline{\includegraphics[width=1\linewidth]{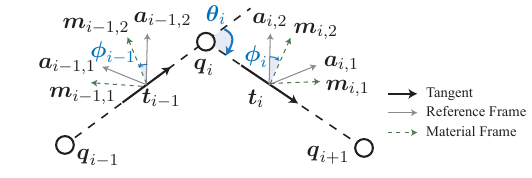}}
\caption{State representation of the discrete elastic rod model. The rod is discretized into point masses connected by elastic edges, with its configuration described by the nodal positions $\mathbf{q}_i$ and material-frame twist angles $\phi_i$. Geometric quantities including the bending angles $\theta$, material frames $\mathbf{m}$, and reference frames $\mathbf{a}$ are determined from ${\mathbf{q},\boldsymbol{\phi}}$}
\label{Fig:DER Node&Edge Demo}
\vspace{-0.5cm}
\end{figure}

The DER model adapted from \cite{jawed2018primer,Choi2024DisMech,Bergou2008DER} is:
\begin{equation}
    \boldsymbol{M}\ddot{\boldsymbol{q}} 
= \boldsymbol{F}_{\text{int}}(\boldsymbol{q}) 
+ \boldsymbol{F}_{\text{ext}}
\label{Eq:DER_original}
\end{equation}
\noindent where $\boldsymbol{q} \in \mathbb{R}^{4N-1}$ is defined as 
$\boldsymbol{q} = [\boldsymbol{q}_0, \, \phi_0, \,  \dots, \boldsymbol{q}_{N-2}, \, \phi_{N-2}, \, \boldsymbol{q}_{N-1}]^\top$,where $\boldsymbol{q}_i$ represents the position of the $i$-th node and $\phi_i$ describes the twist of the corresponding material frame, as illustrated in Fig.~\ref{Fig:DER Node&Edge Demo}. The rod backbone is approximated by $N$ discrete nodes connected by elastic edges, allowing its configuration to be represented using the nodal positions and material-frame twist angles.

The internal force $\boldsymbol{F}_{int}$ accounts for the elastic response of the rod and is obtained from the gradient of its total elastic potential energy. The energy is composed of stretching, bending, and twisting contributions, denoted by $E_s$, $E_b$, and $E_t$, respectively:

\[
\begin{aligned}
E_s & = \frac{1}{2} EA \sum_{i=0}^{N-2} (e_i - \bar{e}_i)^2, 
& \
E_b & = \frac{1}{2} EI \sum_{i=0}^{N-2} \|\boldsymbol{\kappa}_i - \boldsymbol{\bar{\kappa}}_i\|^2 \\
E_t & = \frac{1}{2} GJ \sum_{i=0}^{N-2} (\tau_i - \bar{\tau}_i)^2,
& \
\boldsymbol{F}_{\text{int}}(\boldsymbol{q}) & = -\frac{\partial}{\partial \boldsymbol{q}} \left(E_s + E_b + E_t\right)
\end{aligned}
\]

\noindent Here, $e_i$, $\boldsymbol{\kappa}_i$, and $\tau_i$ denote the discrete edge length, curvature, and twist, respectively, with their reference values denoted by $\bar e_i$, $\boldsymbol{\bar\kappa}_i$, and $\bar\tau_i$. These geometric quantities are determined from $\boldsymbol{q}$ according to the standard discrete differential geometry construction used in DER \cite{jawed2018primer}. Constant scaling factors are omitted when they do not affect the subsequent formulation.

Although DER provides a compact physics-based representation of continuum deformation, its direct application to soft-robot control introduces substantial underactuation. In practice, an accurate discretization typically requires more than ten nodes, yielding a high-dimensional generalized coordinate $\boldsymbol{q}$, whereas a soft robot is commonly driven by only a few independent actuators. For example, the two-segment robot shown in Fig.~\ref{Fig: intro plot} has only two control inputs, $\boldsymbol{u}\in\mathbb{R}^{2}$. Consequently, the dimension of the actuation space is significantly smaller than that of the DER configuration space.

To explicitly characterize this actuation structure for control design, we next reformulate the external force $\boldsymbol{F}_{\text{ext}}$ in terms of the low-dimensional control input $\boldsymbol{u}$.

\subsection{Control-Oriented DER Model for Underactuated Soft Robots: No-Loading Condition}
\label{Sec: Control-Oriented DER Model}

As has been shown previously \cite{liu2026trajGen}, a DER can be represented as a system of point masses connected by elastic edges, with actuation modeled as generalized forces applied to the masses. This naturally introduces the notion of direction and magnitude. 
We hypothesize that the force direction is primarily determined by the actuation mechanical design, while the magnitude is induced by the actuator inputs. 
We propose to represent the external force as the sum of a damping term and an actuation-dependent term:
\begin{equation}
 \boldsymbol{F}_{\text{ext}} = \boldsymbol{D}\dot{\boldsymbol{q}} + \boldsymbol{B}(\boldsymbol{q})\boldsymbol{\Lambda}\boldsymbol{u} 
 \label{Eq: DER_revised}
\end{equation}
\noindent where $\boldsymbol{D}\in\mathbb{R}^{(4N-1)\times(4N-1)}$ is a diagonal damping matrix, $\boldsymbol{B}(\boldsymbol{q})\in\mathbb{R}^{(4N-1)\times m}$ maps the $m$ independent actuation inputs to configuration-dependent force directions, $\boldsymbol{\Lambda}\in\mathbb{R}^{m\times m}$ maps actuator commands to force magnitudes, and $\boldsymbol{u}\in\mathbb{R}^{m}$ denotes the actuator commands, such as chamber pressures for pneumatic systems. This separation follows commonly adopted modeling and calibration assumptions for soft actuators \cite{dickson2025safe, Satina20193DPCC} and renders the DER dynamics control-affine in $\boldsymbol{u}$.

The remaining problem is therefore the construction of $\boldsymbol{B}(\boldsymbol{q})$. The separation between actuation direction and magnitude in Eq.~\eqref{Eq: DER_revised} is not specific to a particular deformation model: $\boldsymbol{B}(\boldsymbol{q})$ represents how the robot's mechanical design and actuator placement distribute actuation forces over the DER coordinates, whereas $\boldsymbol{\Lambda}\boldsymbol{u}$ determines the corresponding force magnitudes. Consequently, different robot designs may admit different structures of $\boldsymbol{B}(\boldsymbol{q})$, provided that their dominant actuation-induced deformation can be characterized.

Like \cite{liu2026trajGen}, we construct one such mapping by considering the canonical deformation pattern of bending-dominated pneumatic soft robots. These systems commonly exhibit approximately piecewise-constant-curvature (PCC) deformation under nominal actuation \cite{Santina2020PCCPlannar}. We therefore use the PCC configuration as a nominal actuation manifold from which the dominant force directions can be inferred. Importantly, PCC is not imposed as a kinematic constraint on the DER model; the robot dynamics remain governed by the full DER coordinates. Instead, the PCC-like deformation serves only as a canonical reference for identifying the spatial distribution of actuation forces and constructing $\boldsymbol{B}(\boldsymbol{q})$. The resulting force-localization property is summarized below.

\begin{figure}[t]
\centerline{\includegraphics[width=1\linewidth]{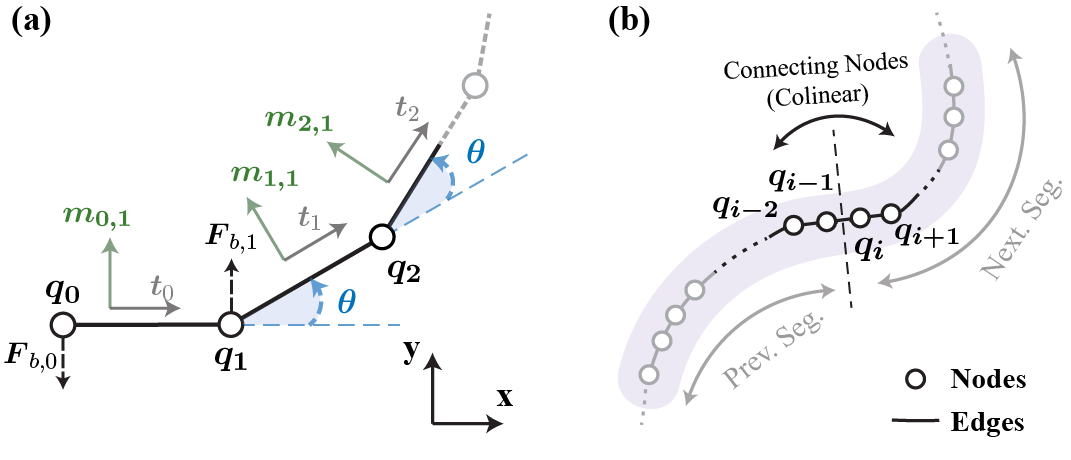}}
\caption{(a) Under PCC-like deformation, bending-induced forces are localized at the boundaries of each segment. (b) Adjacent segments are connected such that their bending-induced actuation forces remain independently represented in the DER force space.}
\label{Fig:DER-PCC Force Localization}
\vspace{-0.3cm}
\end{figure}

\begin{theorem}[DER--PCC Actuation Force Localization]
Consider a DER segment with nodes $\{\boldsymbol{q}_i\}_{i=0}^{n-1}$ under piecewise-constant curvature. 
Under bending-dominated deformation, the internal elastic bending force vector $\boldsymbol{F}_b$ satisfies
\[
\boldsymbol{F}_{b,i} = \boldsymbol{0}, \qquad \forall i \in  \{2,\ldots,n-3\},
\]
\[
\boldsymbol{F}_{b,0} = -\boldsymbol{F}_{b,1}, \quad \boldsymbol{F}_{b,0}\perp \boldsymbol{t}_{0}
\]
\[
\boldsymbol{F}_{b,n-1} = -\boldsymbol{F}_{b,n-2}, \quad \boldsymbol{F}_{b,n-1}\perp \boldsymbol{t}_{n-2}\]
\noindent forming equal-and-opposite force pairs orthogonal to the corresponding boundary edges.
\label{Thm: DER-PCC force localization}
\end{theorem}

\begin{proof}
    As shown in Fig.~\ref{Fig:DER-PCC Force Localization}, under PCC, with no centerline extension or out-of-plane twist:
\[
\boldsymbol{F}_{b,i} = - \frac{\partial E_b}{\partial \boldsymbol{e}_{i-1}} 
+ \frac{\partial E_b}{\partial \boldsymbol{e}_i}.
\]

\noindent For a planar rod with uniform discretization and piecewise-constant curvature, the following relations hold for nodes $\{1, 2, \dots, n-2\}:$
\[
\boldsymbol{\bar{\kappa}}_i = (\bar{\kappa}_{i, 1}, \bar{\kappa}_{i, 2}) \equiv (0, 0) \]
\begin{equation}
    \boldsymbol{\kappa}_i(t) = (\kappa_{i, 1}(t), \kappa_{i, 2}(t))  \equiv(\kappa(t), 0)
    \label{Eq: kappa}
\end{equation}
by 
$\boldsymbol{m}_{k, 1} = (\boldsymbol{t}_k \times -\boldsymbol{E}_3)$, 
$\boldsymbol{m}_{k, 2} := \boldsymbol{t}_{k} \times \boldsymbol{m}_{k, 1}$, and 
$\kappa_{i, 1} 
        := \frac{1}{2}(\boldsymbol{m}_{i-1, 2} + \boldsymbol{m}_{i, 2}) \cdot (\kappa \boldsymbol{b})_{i}$, 
$\kappa_{i, 2} 
        := \frac{1}{2}(\boldsymbol{m}_{i-1, 1} + \boldsymbol{m}_{i, 1}) \cdot (\kappa \boldsymbol{b})_{i}$

\noindent Expanding the bending force using DDG formulation gives:
\[
\boldsymbol{F}_{b,i} \propto 
-\kappa_{i-1} \frac{\partial \kappa_{i-1}}{\partial \boldsymbol{e}_{i-1}}
-\kappa_i \frac{\partial \kappa_i}{\partial \boldsymbol{e}_{i-1}}
+\kappa_i \frac{\partial \kappa_i}{\partial \boldsymbol{e}_i}
+\kappa_{i+1} \frac{\partial \kappa_{i+1}}{\partial \boldsymbol{e}_i}.
\]

\noindent This reduces to:
\[
\boldsymbol{F}_{bi} \propto \kappa 
        \cdot\frac{2\kappa(\cos{\theta} + 1) - 4\sin{\theta}}{||\boldsymbol{e}||(1+\cos{\theta})} \cdot 
        (\boldsymbol{t}_{i-1} - \boldsymbol{t}_{i})
\]

\noindent For constant curvature, by \eqref{Eq: kappa}, 
\[
\kappa_{i, 1}(t) 
    = \kappa(t)
    = 2\tan \frac{\theta(t)}{2}
\]

\noindent Therefore, for nodes in $\{2, 3, \dots n-3\}$, we have $\boldsymbol{F}_{bi} = 0$ by $2\kappa(\cos{\theta} + 1) - 4\sin{\theta} = 0$. 
And, at the boundaries, the symmetry is broken due to missing adjacent terms, yielding
\[
\boldsymbol{F}_{b,0} = -\boldsymbol{F}_{b,1} \propto   \frac{\sin \theta}{(1+\cos \theta)^2}\boldsymbol{m}_{0, 1}
\]
\[
\boldsymbol{F}_{b,n-1} = -\boldsymbol{F}_{b,n-2} \propto \frac{\sin \theta}{(1+\cos \theta)^2} \boldsymbol{m}_{n-2, 1}
\]
Thus, the directions are orthogonal to the corresponding boundary edges, and the bending force is localized at the boundary nodes. 

We therefore assume that actuation forces act only at the boundary nodes, normal to the centerline. 
\end{proof}

This result is consistent with classical \textit{Euler–Bernoulli beam theory}, where constant-curvature deflections occur due to bending moments at boundary conditions only.

For a multi-segment robot, the same force structure can be applied segment-wise when neighboring segments satisfy the following interface condition.

\begin{corollary}[Segment-wise Decoupling]
\label{Cor: segment decouple}
Assume the former segment ends at nodes $\{i-2,i-1\}$ and the latter segment starts from nodes $\{i,i+1\}$, where tangent $i$ is defined by nodes $\{i,i+1\}$, as Fig.~\ref{Fig:DER-PCC Force Localization}(b). 
If the tangents $\boldsymbol{t}_{i-2}, \boldsymbol{t}_{i-1}, \boldsymbol{t}_{i}$ are colinear, then the two segments can be regarded as independent in terms of bending-induced forces.
\end{corollary}

\begin{proof}
    Following the same argument as in Thm.~\ref{Thm: DER-PCC force localization}, we have
\[
\kappa_{k,1}(t)=\kappa_1(t)=2\tan \frac{\theta_1(t)}{2}, \quad \forall k<i-1, 
\]
\[
\kappa_{k,1}(t)=\kappa_2(t) = 2\tan \frac{\theta_2(t)}{2}, \quad \forall k>i.
\]
And $\kappa_{i-1, 1}(t)=\kappa_{i, 1}(t) \equiv 0$, therefore 
\[
\boldsymbol{F}_{b,i-1} = -\boldsymbol{F}_{b,i-2} \propto \frac{\sin \theta_1}{(1+\cos \theta_1)^2} \boldsymbol{m}_{i-2, 1} 
\]
\[
\boldsymbol{F}_{b,i} = -\boldsymbol{F}_{i,1} \propto   \frac{\sin \theta_2}{(1+\cos \theta_2)^2}\boldsymbol{m}_{0, i}
\]
\noindent Thus, the bending force are independent.
\end{proof}

\noindent Based on Thm.~\ref{Thm: DER-PCC force localization} and Cor.~\ref{Cor: segment decouple}, we can construct a sparse, block-structured $\boldsymbol{B}(\boldsymbol{q})$:

\begin{corollary} [$\boldsymbol{B(q)}$ for DER-PCC]
\label{Cor: construct of B(q)}
Let $N_j$ denotes the total node numbers of the $j^{th}$ limb, $N_0:=0$ and define $s_j := \sum_{k=0}^{j-1} N_k$. Consider a rod composed of $M$ PCC-like segments. 
For each segment $j$, define $\boldsymbol{B}^{j} \in \mathbb{R}^{(4N_j-1)\times 1}$, $\boldsymbol{B}^j_i \in \mathbb{R}^{3}$ as:
\[
\boldsymbol{B}^j = 
[\boldsymbol{B}_{s_j}^j, 0, \boldsymbol{B}_{s_j+1}^j, 0, \dots, \boldsymbol{B}_{s_{j}+N_j-2}^j, 0, \boldsymbol{B}_{s_j+N_j-1}^j,]^\top
\]
\[
\boldsymbol{B}_i^j \neq 0 \text{ iff } i \in \{s_j, s_j+1, s_j+N_j-2, s_j+N_j-1\}
\]

Specifically, for $\boldsymbol{B}_i^j$:
\[
\boldsymbol{B}_{s_j}^j = \mathbb{E}_3 \times \boldsymbol{t}_{s_j}, \quad 
\boldsymbol{B}_{s_j+1}^j = - \boldsymbol{B}_{s_j}^j
\]
\[
\boldsymbol{B}_{s_j+N_j-2}^j = -\mathbb{E}_3 \times \boldsymbol{t}_{s_j+N_j-2}, \quad 
\boldsymbol{B}_{s_j+N_j-1}^j = -\boldsymbol{B}_{s_j+N_j-2}^j  
\]

Therefore, we have:
\begin{equation}
\label{Eq: B(q)}
\boldsymbol{B}(\boldsymbol{q})
:=
\begin{bmatrix}
\boldsymbol{B}^1(\boldsymbol{q}) & \mathbf{0} & \cdots & \mathbf{0}\\
\mathbf{0} & \boldsymbol{B}^2(\boldsymbol{q}) & \cdots & \mathbf{0}\\
\vdots & \vdots & \ddots & \vdots\\
\mathbf{0} & \mathbf{0} & \cdots & \boldsymbol{B}^M(\boldsymbol{q})
\end{bmatrix}
\end{equation}

\end{corollary}

\begin{proof}
    From Thm.~\ref{Thm: DER-PCC force localization} and Cor.~\ref{Cor: segment decouple}, internal bending force for $j^{th}$ limb 
$\boldsymbol{F}_b^j$ is supported only at boundary nodes and satisfies 
$\boldsymbol{F}_{b,i}^j \propto \pm (\mathbb{E}_3 \times \boldsymbol{t}_i)$.
Defining $\boldsymbol{B}_i^j := -\boldsymbol{F}_{b,i}^j / \|\boldsymbol{F}_{b,i}^j\|$ yields the result.
\end{proof}

\noindent Crucially, eqn. \eqref{Eq: B(q)} depends only on the geometry of the rod configuration through $\boldsymbol{t}_i$, and is independent of the actuation input $\boldsymbol{u}$ and time explicitly.

However, the control-oriented DER formulation proposed in previous work \cite{liu2026trajGen} was derived and experimentally evaluated primarily under nominal PCC-like deformation, leaving its applicability beyond this nominal manifold to be investigated. In particular, external loading can drive the robot away from its nominal actuation manifold while the underlying actuator mechanism remains unchanged, raising the question of whether the actuation mapping $\boldsymbol{B}(\boldsymbol{q})$ remains suitable for control under such deformation. Gravity provides a particularly relevant setting for investigating this question: it introduces a persistent, configuration-dependent external load that naturally induces non-PCC deformation, while its force structure is known a priori and can be explicitly incorporated into the DER dynamics. Therefore, in the following sections, we extend the proposed DER formulation to configuration regulation under gravity and investigate whether the nominal actuation structure can be retained for feedback and feedforward control beyond the PCC-like manifold.

\subsection{Configuration Regulation under External Loading}

Building upon Eqs.~\ref{Eq:DER_original} and \ref{Eq: DER_revised}, we extend the control-oriented DER dynamics to explicitly account for external loading:
\begin{equation}
    \boldsymbol{M}\ddot{\boldsymbol{q}}
    =
    \boldsymbol{F}_{\mathrm{int}}(\boldsymbol{q})
    + \boldsymbol{F}_{a}
    + \boldsymbol{D}\dot{\boldsymbol{q}}
    + \boldsymbol{B}(\boldsymbol{q})\boldsymbol{\Lambda}\boldsymbol{u},
    \label{Eq: generalized gravity DER}
\end{equation}
where $\boldsymbol{F}_{a} \in \mathbb{R}^{4N-1}$ denotes an \textit{known, constant} external applied load to the robot. For example, this manuscript takes $\boldsymbol{F}_a$ as gravitational loading. In this setting, the generalized applied load due to gravity is applied directly to the DER point-mass nodes:
\begin{equation*}
    \boldsymbol{F}_{a}
    =
    [m_0\boldsymbol{g},\,0,\,
    m_1\boldsymbol{g},\,0,\,
    \ldots,\,
    0,\,m_{N-1}\boldsymbol{g}]^\top.
\end{equation*}
Here, $m_i$ denotes the lumped mass associated with node $i$, and $\boldsymbol{g}\in\mathbb{R}^3$ is the gravitational acceleration vector. The resulting loading-induced deformation is not prescribed explicitly, but is instead determined by the full DER dynamics through the interaction between loading, elastic, and actuation forces.

This formulation allows the robot configuration to deviate from the nominal PCC-like actuation manifold under external loading while retaining the actuation structure $\boldsymbol{B}(\boldsymbol{q})$ derived in Sec.~\ref{Sec: Control-Oriented DER Model}. As the magnitude of the actuation force increases relative to external loading, loading-induced deformation becomes less dominant, and the resulting configuration is expected to approach the nominal actuation manifold, consistent with the physical behavior of the robot.

Define the actuator-induced generalized force as
\begin{equation*}
    \boldsymbol{F}_{\mathrm{act}}
    =
    \boldsymbol{B}(\boldsymbol{q})\boldsymbol{\Lambda}\boldsymbol{u}.
\end{equation*}
For a desired static configuration $\boldsymbol{q}_d$, the feedforward input $\boldsymbol{u}_{\mathrm{ff}}$ is chosen to satisfy the static equilibrium condition
\begin{equation*}
    \boldsymbol{F}_{\mathrm{int}}(\boldsymbol{q}_d)
    + \boldsymbol{F}_{a}
    + \boldsymbol{B}(\boldsymbol{q}_d)
      \boldsymbol{\Lambda}\boldsymbol{u}_{\mathrm{ff}}
    =
    \boldsymbol{0}.
\end{equation*}
Accordingly, we define
\begin{equation}
    \boldsymbol{u}_{\mathrm{ff}}
    :=
    \left(
    \boldsymbol{B}(\boldsymbol{q}_d)\boldsymbol{\Lambda}
    \right)^\dagger
    \left[
    -\boldsymbol{F}_{\mathrm{int}}(\boldsymbol{q}_d)
    -\boldsymbol{F}_{a}
    \right],
    \label{Eq: definition of u_ff}
\end{equation}
where $(\cdot)^\dagger$ denotes the Moore--Penrose pseudoinverse.

However, under the feedforward input alone, the system may reach an equilibrium configuration $\boldsymbol{q}_e$ such that $\boldsymbol{q}_e \neq \boldsymbol{q}_d$, while
\begin{equation*}
    \boldsymbol{F}_{\mathrm{int}}(\boldsymbol{q}_e)
    + \boldsymbol{F}_{a}
    + \boldsymbol{B}(\boldsymbol{q}_e)
      \boldsymbol{\Lambda}\boldsymbol{u}_{\mathrm{ff}}
    =
    \boldsymbol{0}.
\end{equation*}
To regulate the configuration toward $\boldsymbol{q}_d$, we introduce a virtual spring force in the generalized-force space,
\begin{equation*}
    \boldsymbol{F}
    =
    \boldsymbol{K}_p
    (\boldsymbol{q}_d-\boldsymbol{q}),
\end{equation*}
which is projected onto the available actuation subspace through
\begin{equation}
    \boldsymbol{u}_{\mathrm{fb}}
    =
    \left(
    \boldsymbol{B}(\boldsymbol{q})\boldsymbol{\Lambda}
    \right)^\dagger
    \boldsymbol{K}_p
    (\boldsymbol{q}_d-\boldsymbol{q}).
    \label{Eq: definition of u_fb}
\end{equation}
The resulting control input is therefore
\begin{equation}
    \boldsymbol{u}
    =
    \boldsymbol{u}_{\mathrm{ff}}
    +
    \boldsymbol{u}_{\mathrm{fb}}.
    \label{Eq: gravity controller}
\end{equation}

\subsection{Locally Stability Analysis}
The stability analysis of the proposed controller presents two main challenges. First, due to the underactuated nature of the soft robot, the feedback controller can only generate forces within the available actuation subspace, leaving the remaining configuration directions to be stabilized by the passive mechanical response. Second, the configuration-dependent actuation mapping introduces a nonlinear relationship between the configuration error and the resulting generalized forces, complicating the construction of a Lyapunov function. To address these challenges, we characterize the feedback action through a projection onto the actuation subspace and establish local potential functions for the actuation forces. These potential functions allow the closed-loop system to be analyzed using an energy-based Lyapunov function, while the stability of the unactuated directions is examined through the Hessian of the total potential energy.

We next analyze the stability of the proposed configuration
controller around the desired equilibrium $\boldsymbol{q}_d$.
For clarity, we first consider a single soft-robot limb; the analysis
extends to multiple segments under the segment-wise actuation
decomposition introduced in Sec.~\ref{Sec: Control-Oriented DER Model}.

Under the controller proposed in Eq.~\ref{Eq: definition of u_ff}, Eq.~\ref{Eq: definition of u_fb}, Eq.~\ref{Eq: gravity controller}, the closed-loop
dynamics are
\begin{equation}
\begin{aligned}
\boldsymbol{M}\ddot{\boldsymbol{q}}
={}&
\boldsymbol{F}_{\mathrm{int}}(\boldsymbol{q})
+\boldsymbol{D}\dot{\boldsymbol{q}}
+\boldsymbol{F}_a \\
&+
\boldsymbol{B}(\boldsymbol{q})\Lambda
\boldsymbol{u}_{\mathrm{ff}}
+
\boldsymbol{B}(\boldsymbol{q})\Lambda
\boldsymbol{u}_{\mathrm{fb}},
\end{aligned}
\label{Eq: closed_loop_gravity}
\end{equation}

Define the projection onto the instantaneous actuation subspace as
\begin{equation*}
\boldsymbol{P}(\boldsymbol{q})
:=
\boldsymbol{B}(\boldsymbol{q})\Lambda
\left(
\boldsymbol{B}(\boldsymbol{q})\Lambda
\right)^\dagger .
\label{Eq: actuation_projection}
\end{equation*}
The generalized feedback force applied to the DER system is therefore
\begin{equation}
\boldsymbol{F}_{\mathrm{fb}}
=\boldsymbol{B(q)}\Lambda u_{fb}
=
-k_p
\boldsymbol{P}(\boldsymbol{q})
(\boldsymbol{q}-\boldsymbol{q}_d).
\label{Eq: projected_feedback_force}
\end{equation}

\begin{assumption}[Locally inextensible deformation]
\label{Ass: local_inextensibility}
In a neighborhood of the desired configuration $\boldsymbol{q}_d$,
the lengths of the boundary edges are locally constant.
\end{assumption}

\begin{Lemma}[Local feedforward potential]
\label{Lemma: feedforward_potential}
Under Assumption~\ref{Ass: local_inextensibility}, the generalized
feedforward actuation force admits a local potential
$U_{\mathrm{ff}}(\boldsymbol{q})$ such that
\begin{equation*}
-\nabla U_{\mathrm{ff}}(\boldsymbol{q})
=
\boldsymbol{B}(\boldsymbol{q})
\Lambda\boldsymbol{u}_{\mathrm{ff}}.
\end{equation*}
\end{Lemma}

\begin{proof}
For an edge
$\boldsymbol{e}_i=\boldsymbol{q}_{i+1}-\boldsymbol{q}_i = [x_i,  y_i]^\top$
with length $\ell_i$ and orientation $\theta_i = tan^{-1}(\frac{y_i}{x_i})$,
\begin{equation*}
\nabla_{\boldsymbol{e}_i}\theta_i
=
\frac{1}{\ell_i}
\mathbb{E}_3\times\boldsymbol{t}_i.
\end{equation*}
Therefore,
\begin{equation*}
\nabla_{\boldsymbol{q}_i}\theta_i
=
-\frac{1}{\ell_i}
\mathbb{E}_3\times\boldsymbol{t}_i,
\qquad
\nabla_{\boldsymbol{q}_{i+1}}\theta_i
=
\frac{1}{\ell_i}
\mathbb{E}_3\times\boldsymbol{t}_i.
\end{equation*}

For a single limb, $\boldsymbol{B}(\boldsymbol{q})$ is nonzero only
at the boundary nodes. Denoting the orientations and lengths of the
first and last edges by $(\theta_s,\ell_s)$ and $(\theta_e,\ell_e)$,
respectively, define
\begin{equation*}
\psi(\boldsymbol{q})
=
-\ell_s\theta_s+\ell_e\theta_e.
\end{equation*}
Under Assumption~\ref{Ass: local_inextensibility}, the boundary-force
structure derived in Sec.~\ref{Sec: Control-Oriented DER Model} gives
\begin{equation*}
\boldsymbol{B}(\boldsymbol{q})
=
\nabla_{\boldsymbol{q}}\psi(\boldsymbol{q}).
\end{equation*}
Since $\boldsymbol{u}_{\mathrm{ff}}$ is constant for a fixed desired
configuration $\boldsymbol{q}_d$, define
\begin{equation}
U_{\mathrm{ff}}(\boldsymbol{q})
:=
-\Lambda\boldsymbol{u}_{\mathrm{ff}}\,
\psi(\boldsymbol{q}),
\end{equation}
which yields the desired result.
\end{proof}
\begin{Lemma}[Local feedback potential]
\label{Lemma: feedback_potential}
    By Eq.~\ref{Eq: projected_feedback_force}, the generalized feedback actuation force admits a local potential $U_{fb}(\boldsymbol{q})$ such that
    \[
    \boldsymbol{F_{fb}} = -\nabla_{\boldsymbol{q}}U_{fb} + O(||\boldsymbol{q-q_d}||^2)
    \]
\end{Lemma}
\begin{proof}
    The feedback force in Eq.~\ref{Eq: projected_feedback_force} is
interpreted locally as a virtual spring restricted to the actuation
subspace. Consider the local potential
\begin{equation}
U_{\mathrm{fb}}(\boldsymbol{q})
=
\frac{1}{2}k_p
(\boldsymbol{q}-\boldsymbol{q}_d)^\top
\boldsymbol{P}(\boldsymbol{q})
(\boldsymbol{q}-\boldsymbol{q}_d).
\label{Eq: feedback_potential}
\end{equation}
Thus:
\begin{equation*}
    \nabla_{\boldsymbol{q}}U_{fb} = k_p \boldsymbol{P(q) (q-q_d)} + \frac{1}{2}k_p \boldsymbol{(q-q_d)^\top \frac{\partial P(q)}{\partial q}(q-q_d)} 
\end{equation*}
Therefore
\begin{equation*}
    \boldsymbol{F_{fb}} = -\nabla_{\boldsymbol{q}}U_{fb} + O(||\boldsymbol{q-q_d}||^2)
\end{equation*}

The residual term is second-order in the configuration
error and therefore does not affect the first-order
linearization of the closed-loop dynamics at $q_d$.
\end{proof}

\begin{assumption}[Equilibrium feasibility]
\label{Ass: equilibrium_feasibility}
The generalized external load $\boldsymbol{F_a}$ is a known constant vector,
independent of the robot configuration and time. At the desired configuration $\boldsymbol{q}_d$,
\begin{equation}
\boldsymbol{F}_{\mathrm{int}}(\boldsymbol{q}_d)
+\boldsymbol{F}_a
\in
\operatorname{Col}
\left(
\boldsymbol{B}(\boldsymbol{q}_d)\Lambda
\right).
\end{equation}
\end{assumption}

\begin{assumption}[Passive restoring stability]
\label{Ass: passive_restoring}
At $\boldsymbol{q}_d$, infinitesimal perturbations along the
unactuated subspace are locally restored by the passive mechanical
forces of the system.
\end{assumption}

\begin{theorem}[Local exponential stability of the
desired configuration]
\label{Thm: local_stability}
Suppose Assumptions~\ref{Ass: local_inextensibility}--%
\ref{Ass: passive_restoring} hold and the damping satisfies
$\boldsymbol{D}\prec 0$.
Then there exists a sufficiently large feedback gain $k_p>0$
such that the desired equilibrium
$(\boldsymbol{q},\dot{\boldsymbol{q}})
=(\boldsymbol{q}_d,\boldsymbol{0})$
is locally exponentially stable.
\end{theorem}

\begin{proof}
    By lemma.~\ref{Lemma: feedforward_potential}, lemma.~\ref{Lemma: feedback_potential} and Eq.\ref{Eq:DER_original}, 
    
    the closed-loop dynamics can be expressed as
    \[
    \boldsymbol{M\ddot q} =
    -\nabla_q U_{\mathrm{tot}}(\boldsymbol{q})
    +\boldsymbol{D\dot q}+\boldsymbol{r(q)},
    \]
    where
    \[
    U_{\mathrm{tot}} =
    U_q+U_a+U_{\mathrm{ff}}+U_{\mathrm{fb}},
    \]
    \begin{align*}
        -\nabla U_q &= \boldsymbol{F_{int}}, &\quad -\nabla U_a &= \boldsymbol{F_a}
    \end{align*}
    and $\boldsymbol{r(q)}=O(||\boldsymbol{q-q_d}||^2)$

    By Assumption.~\ref{Ass: equilibrium_feasibility}, $\nabla U_{tot}(\boldsymbol{q_d}) = -\boldsymbol{F_{int} - F_a - B(q_d)} \Lambda \boldsymbol{u_{ff}} = 0 $

    Let $H=\nabla_q^2 U_{\mathrm{tot}}(\boldsymbol{q_d})$.
    The linearized closed-loop dynamics at $(\boldsymbol{q_d,0})$
    are therefore given by
    \[
    \boldsymbol{M\ddot e}=\boldsymbol{D\dot e-He},
    \]
    where $\boldsymbol{e}=\boldsymbol{q-q_d}$.
    We next establish positive definiteness of $\boldsymbol{H}$.
    
    \[
    \boldsymbol{H} = \boldsymbol{H_q + H_a + H_{ff} + H_{fb} = H_0 + H_{fb}}
    \]
where hessian matrix $\boldsymbol{H_a   } = \boldsymbol{0}$, $\boldsymbol{H_0} := \boldsymbol{H_q + H_{ff}}$, and $\boldsymbol{H_{fb}} = k_p \boldsymbol{P(q_d)}$ by Eq.~\ref{Eq: feedback_potential}.

Denote 
\[\boldsymbol{U_a} = \text{orthonormal basis of } \operatorname{Col}(\boldsymbol{P(q_d))}, \in \mathbb{R}^{n \times 1}\]
\[\boldsymbol{U_u} = \text{orthonormal basis of } \operatorname{Null}(\boldsymbol{P(q_d))}, \in \mathbb{R}^{n \times (n-1)}\]
$\boldsymbol{T} = [\boldsymbol{U_a, U_u}]$. Changing basis, $\boldsymbol{\hat{H_0}} := \boldsymbol{T^\top H_0 T}, \ \boldsymbol{\hat{H}_{fb}} := \boldsymbol{T^\top H_{fb} T}$,  and thus:
\[
\nabla^2U_{tot}(\boldsymbol{q_d}) \succ 0 \Leftrightarrow \boldsymbol{\hat{H}_{0}(q_d) + \hat{H}_{fb}(q_d)} \succ 0
\]

For $\boldsymbol{\hat{H}_{fb}}$, it is known that $\boldsymbol{P(q_d)U_a} = \boldsymbol{U_a}$, $\boldsymbol{P(q_d)U_u} = \boldsymbol{0}$:
\[
\boldsymbol{\hat{H}_{fb}(q_d)} = k_p
\begin{bmatrix}
    \boldsymbol{U_a^\top P(q_d)U_a} & \boldsymbol{U_a^\top P(q_d)U_u}\\
    \boldsymbol{U_u^\top P(q_d) U_a} & \boldsymbol{U_u^\top P(q_d)U_u}
\end{bmatrix}
= k_p
\begin{bmatrix}
    1 & \boldsymbol{0}\\
    \boldsymbol{0} & \boldsymbol{0} 
\end{bmatrix}
\]

Similarly, 
\[
\boldsymbol{\hat{H}_0(q_d)} = 
\begin{bmatrix}
    \boldsymbol{U_a^\top H_0 U_a} & \boldsymbol{U_a^\top H_0 U_u}\\
    \boldsymbol{U_u^\top H_0 U_a} & \boldsymbol{U_u^\top H_0 U_u}
\end{bmatrix}
 = 
\begin{bmatrix}
    H_{aa} & \boldsymbol{H_{au}}\\
    \boldsymbol{H_{au}^\top} & \boldsymbol{H_{uu}}
\end{bmatrix}
\]

Therefore:
\begin{equation}
    \boldsymbol{\hat{H}_0(q_d)} + \boldsymbol{\hat{H}_{fb}(q_d)} = 
\begin{bmatrix}
    H_{aa} + k_p & \boldsymbol{H_{au}}\\
    \boldsymbol{H_{au}^\top} & \boldsymbol{H_{uu}}
\end{bmatrix}
\label{Eq: Hessian of minimal}
\end{equation}

By Assumption.~\ref{Ass: passive_restoring}, take $\boldsymbol{F_0(q)} = \boldsymbol{F_{int}(q)} + \boldsymbol{F_{ff}(q)}$, for $\forall \delta{\boldsymbol{q_u}} \in \operatorname{Null}(\boldsymbol{P(q_d)})$:
\[
\boldsymbol{F_0}(\boldsymbol{q_d} + \boldsymbol{\delta q_u}) = \boldsymbol{F_0(q_d)} - \boldsymbol{H_0 \delta q_u} + O(||\boldsymbol{\delta q_u}||^2) 
\]
thus:
\[
\Delta \boldsymbol{F_0} = \boldsymbol{-H_0 \delta q_u}
\]
By "restoring", we expect the work during displacement is negative: 
\[
\boldsymbol{\delta q_u ^\top \Delta F_0} < 0 \rightarrow \boldsymbol{\delta q_u^\top H_0 q_u} >0 
\]
As this stand for any $\delta \boldsymbol{q_u} \in \operatorname{Null}(P(q_d))$, we have $ \boldsymbol{H_{uu}} \succ 0$

With $\boldsymbol{H_{uu}} \succ 0$, applying Schur complement to Eq.~\ref{Eq: Hessian of minimal}:
\[
\boldsymbol{\hat{H}_0(q_d)} + \boldsymbol{\hat{H}_{fb}(q_d)} \succ 0 \Leftrightarrow H_{aa} + K_p - \boldsymbol{H_{au}H_{uu}^{-1}H_{au}^\top} > 0
\]

Therefore, take
\[
k_p > \boldsymbol{H_{au}H_{uu}^{-1}H_{au}^\top} - H_{aa}
\]

Thus, $\boldsymbol{H}\succ 0$. Consider the Lyapunov function
for the linearized system,
\[
V_L=\frac{1}{2}\boldsymbol{\dot e^\top M\dot e}
+\frac{1}{2}\boldsymbol{e^\top He}.
\]
Since $\boldsymbol{M}\succ 0$ and $\boldsymbol{H}\succ 0$, $V_L$ is positive definite. Its time derivative satisfies
\[
\dot V_L=\boldsymbol{\dot e^\top D\dot e}\leq 0.
\]

The set $\{\dot V_L=0\}$ corresponds to $\boldsymbol{\dot e}=0$.
The only invariant trajectory in this set satisfies
$\boldsymbol{He}=0$, which implies $\boldsymbol{e}=0$ since $\boldsymbol{H}\succ 0$.
By LaSalle's invariance principle, the linearized
system is asymptotically stable and hence exponentially
stable.

By Lyapunov's indirect method, the equilibrium
$(\boldsymbol{q_d,0})$ of the nonlinear closed-loop system is
locally exponentially stable.

\end{proof}

\section{Configuration Reconstruction and Zero-Input Calibration}

The control policy assumes access to the full configuration $\boldsymbol{q}$, whereas only sparse measurements are available in practice. Using a small number of AprilTags \cite{olson2011apriltag} attached to the robot, we reconstruct the full configuration based on PCC geometry and subsequently calibrate the zero-input offset using the reconstructed configuration.

\subsection{Configuration Reconstruction}

Geometric curve approximations are commonly used to reconstruct the continuous deformation of soft and continuum robots from limited measurements \cite{Toshimitsu2021morePCC,guo2019continuum}. In particular, piecewise geometric representations provide a low-dimensional approximation of otherwise nonuniform deformation. Following this idea, we employ multiple PCC arcs as a simple geometric representation to reconstruct the full DER configuration from sparse  measurements.

Let $\Delta\theta_j$ denote the total turning angle over the $j$-th 
reconstruction interval. Depending on the robotic platform, these 
turning angles may be obtained directly from onboard measurements 
or inferred from sparse orientation measurements. As illustrated 
in Fig.~\ref{Fig: intro plot}, five AprilTags are distributed along 
the two-segment limb, located at the base, midpoint, and end of 
each segment. The tags partition the limb into four reconstruction 
intervals, with the total turning angle of each interval given by
\begin{equation*}
    \Delta\theta_j = \phi_j - \phi_{j-1},
\end{equation*}
where $\phi_j$ denotes the measured orientation of the $j$-th 
AprilTag.

Each interval is approximated by a constant-curvature arc and 
discretized according to the prescribed DER edge lengths. For 
the $j$-th interval containing $n_j$ edges, the incremental 
turning angle is defined as
\begin{equation*}
    \delta\theta_j = \frac{\Delta\theta_j}{n_j}.
\end{equation*}
Starting from the known base position and orientation, the 
nodal positions are recursively reconstructed as
\begin{equation*}
    \hat{\boldsymbol{x}}_{j,k}
    =
    \hat{\boldsymbol{x}}_{j,k-1}
    + \ell_{j,k}\hat{\boldsymbol{t}}_{j,k},
\end{equation*}
where $\ell_{j,k}$ is the prescribed edge length and 
$\hat{\boldsymbol{t}}_{j,k}$ is the reconstructed unit tangent 
of the $k$-th edge in the $j$-th interval, given by
\begin{equation*}
    \hat{\boldsymbol{t}}_{j,k}
    =
    \boldsymbol{R}_z(k\delta\theta_j)
    \hat{\boldsymbol{t}}_{j,0},
    \quad k=1,\ldots,n_j,
\end{equation*}
where $\boldsymbol{R}_z(\cdot)$ denotes the rotation matrix 
about the normal axis of the deformation plane and 
$\hat{\boldsymbol{t}}_{j,0}$ denotes the incoming tangent 
direction of the interval.

Collecting the reconstructed nodal positions and setting the 
twist angles to zero for planar deformation, the reconstructed 
DER configuration can be expressed as
\begin{equation}
    \hat{\boldsymbol{q}}
    =
    \mathcal{R}(\boldsymbol{\Delta\theta}),
    \quad
    \boldsymbol{\Delta\theta}
    =
    [\Delta\theta_1,\ldots,\Delta\theta_m]^\top,
\end{equation}
where $\mathcal{R}$ denotes the geometric reconstruction mapping 
with prescribed edge lengths and base pose, and $m$ is the 
number of reconstruction intervals. Importantly, the reconstruction 
uses turning angles rather than measured absolute positions, 
thereby preserving the prescribed edge lengths of the DER 
discretization.

The PCC representation is used here solely for state reconstruction and does not impose a PCC constraint on the physical deformation. The robot may exhibit nonuniform bending, while the multiple PCC arcs provide a computationally simple approximation of the unobserved shape between sparse measurements. Accordingly, the reconstructed configuration \(\hat{\boldsymbol q}\) should be interpreted as an approximation of the actual DER configuration \(\boldsymbol q\).

At the interface between the two segments, an additional bridging edge is introduced to maintain consistency with the segment-wise decoupling condition in Corollary~\ref{Cor: segment decouple}. The bridging edge and its adjacent edges are constructed to be collinear, thereby preserving the interface condition under which the bending-induced forces of neighboring segments can be treated independently.

\subsection{Zero-Input Calibration}

The configuration reconstruction introduces a discrepancy between the reconstructed state and the real configuration of the DER model. This discrepancy is particularly relevant to the feedforward controller, since the internal and external loading forces evaluated at the reconstructed configuration do not necessarily satisfy the equilibrium condition. We therefore calibrate the feedforward input at the zero-actuation configuration to align the model-based control input with the physical zero-input condition.

Denote $\hat{\boldsymbol q}_{0}$ as the configuration reconstructed from AprilTag measurements when no actuation is applied. Although the physical robot is at its passive equilibrium under this condition, $\hat{\boldsymbol q}_{0}$ is only an approximation of the actual equilibrium configuration. Consequently, evaluating the DER force model at the reconstructed configuration generally yields

$$
\boldsymbol F_{\mathrm{int}}(\hat{\boldsymbol q}_{0})
+\boldsymbol F_a \neq \boldsymbol 0.
$$

Direct application of the feedforward controller would therefore predict a nonzero actuation input for a configuration corresponding physically to zero actuation. We define this input bias as

$$
\boldsymbol u_{\mathrm{offset}}
=
\left(\boldsymbol B(\hat{\boldsymbol q}_{0})\boldsymbol\Lambda\right)^\dagger
\left(
-\boldsymbol F_{\mathrm{int}}(\hat{\boldsymbol q}_{0})
-\boldsymbol F_a
\right).
$$

For a desired configuration $\hat{\boldsymbol q}_{d}$ reconstructed using the same procedure, the calibrated feedforward input is then given by

\begin{equation}
    \boldsymbol u_{\mathrm{ff}}
=
\left(\boldsymbol B(\hat{\boldsymbol q}_{d})\boldsymbol\Lambda\right)^\dagger
\left(
-\boldsymbol F_{\mathrm{int}}(\hat{\boldsymbol q}_{d})
-\boldsymbol F_a
\right)
-\boldsymbol u_{\mathrm{offset}}.
\label{Eq: calibrated u_ff}
\end{equation}

The calibrated feedforward input in Eq.~\ref{Eq: calibrated u_ff} replaces the nominal feedforward input in Eq.~\ref{Eq: definition of u_ff} when implementing the controller on the physical robot. Accordingly, the combined feedforward and feedback control law retains the structure of Eq.~\ref{Eq: gravity controller}, with the zero-input offset compensation already included in the calibrated feedforward term.

The offset calibration does not attempt to compensate for the configuration reconstruction error over the entire state space. Instead, it aligns the model-based feedforward mapping with the experimentally defined zero-input reference, such that

$$
\hat{\boldsymbol q}_{d}=\hat{\boldsymbol q}_{0}
\quad\Longrightarrow\quad
\boldsymbol u_{\mathrm{ff}}=\boldsymbol 0.
$$

\section{Experiments}
\label{sec: Experiment}
Taking gravitational loading as a case of external loading, this section presents the experimental platform and two experiments evaluating the proposed DER-based modeling and control framework. The first experiment compares the feedforward performance of DER and a baseline PCC model to assess model fidelity under gravitational loading. The second experiment evaluates the effectiveness of the proposed feedback controller in reducing steady-state configuration error.

\begin{figure}[h]
\centerline{\includegraphics[width=1\linewidth]{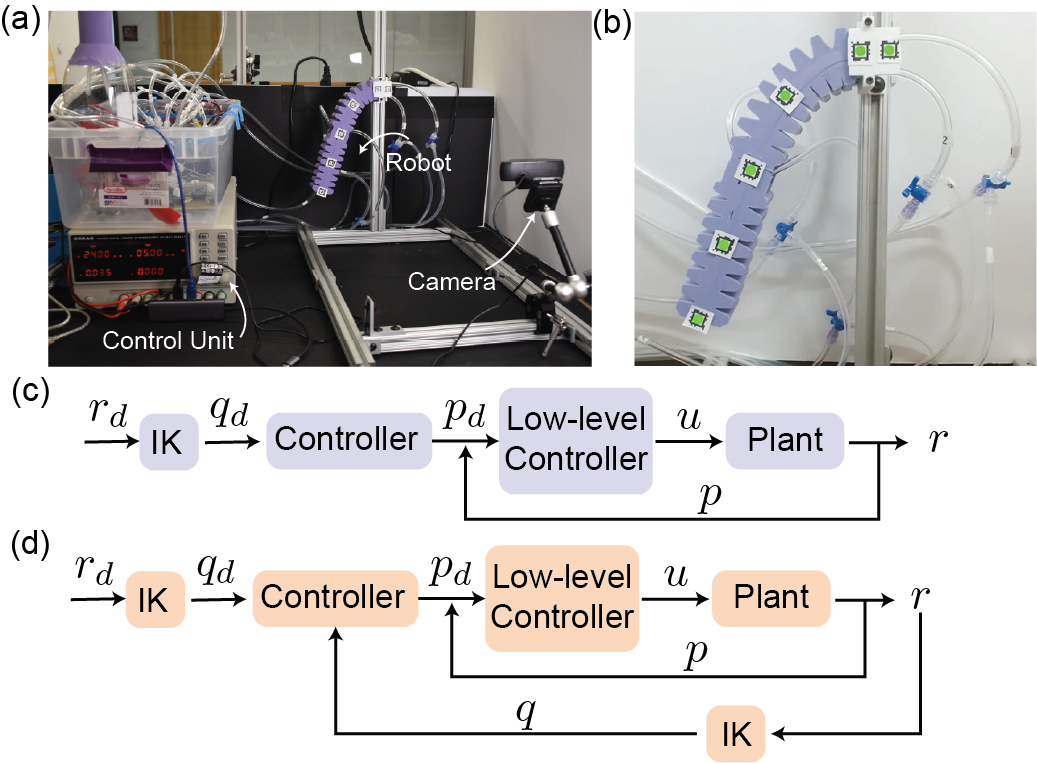}}
\caption{Experimental platform and control architectures for configuration regulation under gravity. (a) Experimental setup showing the pneumatic control unit, soft robot, and overhead camera. (b) Close-up of the two-segment soft robot with AprilTags attached for configuration measurement. The robot is mounted horizontally to induce gravity-dependent deformation. (c) Feedforward-only control architecture used to evaluate model fidelity, with either DER- or PCC-based inverse kinematics and feedforward pressure prediction. (d) Feedforward-plus-feedback control architecture using the DER model, where the measured configuration is fed back to compensate for residual configuration errors. Both architectures employ a low-level pressure controller to regulate the pneumatic actuators.}
\label{Fig: experiment setup}
\vspace{-0.3cm}
\end{figure}

\subsection{Hardware Setup}
The experimental platform\cite{Garcia2026SRC} consists of a two-segment pneumatic soft robot with four chambers, as shown in Fig.~\ref{Fig: experiment setup}. Each segment is actuated by the pressure differential between a pair of chambers, producing planar bending motion. The robot is approximately $25~\text{cm}$ long and fabricated from silicone elastomer (Smooth-Sil 945, Smooth-On).

AprilTags are attached along the robot body and tracked by an overhead camera to obtain configuration measurements through computer vision. To induce substantial gravity-dependent deformation, the robot is mounted with its undeformed longitudinal axis perpendicular to the gravity direction, as shown in Fig.~\ref{Fig: experiment setup}(b).

The high-level controller operates at $20~\text{Hz}$ and generates the desired pressure differential input $\boldsymbol{u}\in\mathbb{R}^2$. A low-level pressure controller regulates the chamber pressures by modulating airflow from a pressurized reservoir through proportional valves. The pressure regulation system achieves a response latency of less than $10~\text{ms}$.

\subsection{Experimental Setup}
Two experiments are conducted to evaluate the proposed framework. Both experiments use the same four desired configurations as setpoints, allowing consistent evaluation of model fidelity and control performance.

\textit{Experiment 1: DER and PCC Feedforward Comparison.}
The first experiment evaluates the ability of the DER and PCC models to predict the actuation inputs required to achieve desired configurations. For the proposed DER model, the feedforward input is computed from Eq.~\ref{Eq: calibrated u_ff} as:
\[
\boldsymbol u_{\mathrm{ff}}^{DER}
=
\left(\boldsymbol B(\hat{\boldsymbol q}_{d})\boldsymbol\Lambda\right)^\dagger
\left(
-\boldsymbol F_{\mathrm{int}}(\hat{\boldsymbol q}_{d})
-\boldsymbol F_g
\right)
-\boldsymbol u_{\mathrm{offset}}.
\]
For the baseline PCC model \cite{Santina2020PCCPlannar}, the feedforward input is computed as:
\[
    \boldsymbol{u}_{\mathrm{ff}}^{\mathrm{PCC}} =
    M(\hat{\boldsymbol q}_{d})\ddot{\hat{\boldsymbol q}}_{d}
    + C(\hat{\boldsymbol q}_{d},\dot{\hat{\boldsymbol q}}_{d})\dot{\hat{\boldsymbol q}}_{d}
    + G(\hat{\boldsymbol q}_{d})
    + K\hat{\boldsymbol q}_{d}
    + D\dot{\hat{\boldsymbol q}}_{d}.
\]

For both models, the computed feedforward inputs are applied directly to the robot without high-level feedback compensation. This open-loop comparison isolates the effect of model-based feedforward prediction on configuration regulation. One trial is conducted for each of the four setpoints using each model. The corresponding control architecture is illustrated in Fig.~\ref{Fig: experiment setup}(c).

\begin{figure}[h]
    \centering
    \includegraphics[width=\columnwidth]{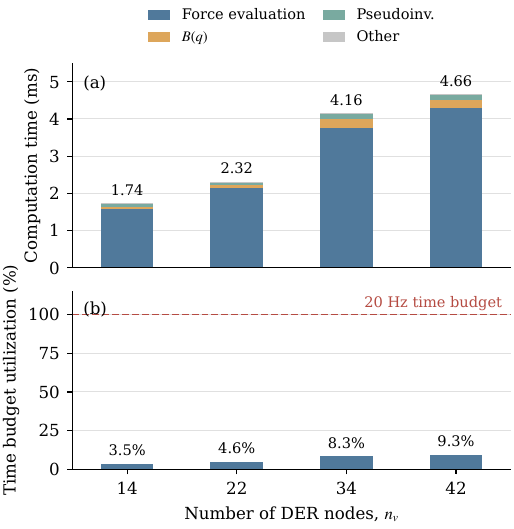}
    \caption{Computational efficiency at different DER
    discretization resolutions.
    (a) Breakdown of the average feedforward computation time.
    (b) Average feedforward computation time as a percentage
    of the sampling period of the 20 Hz controller.}
    \label{fig:computation_time}
\end{figure}

\begin{figure*}[t]
\centerline{\includegraphics[width=1\linewidth]{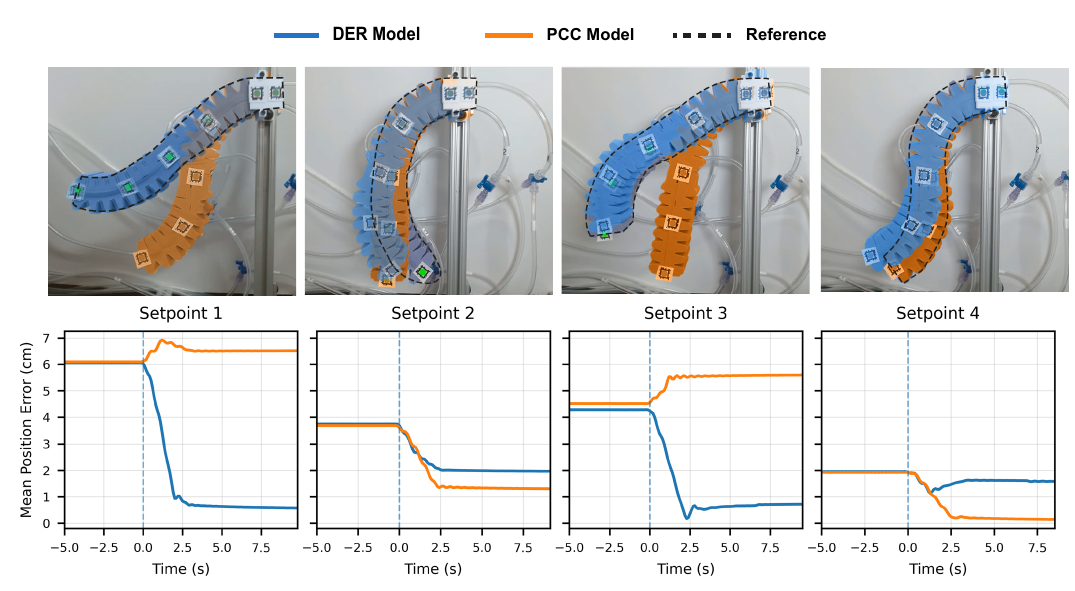}}
\caption{Experimental comparison of DER-based and PCC-based feedforward control across four target configurations under gravity. Top: Robot configurations obtained using the DER (blue) and PCC (orange) feedforward inputs, overlaid with the reference configurations (black dashed lines). Bottom: Mean AprilTag position errors over time for the corresponding feedforward controllers. The vertical dashed lines indicate the application of the feedforward inputs at \(t=0\) s. The DER-based controller achieves lower configuration errors at Setpoints 1 and 3, where the PCC model fails to accurately predict the required actuation under gravity-induced nonuniform deformation.}
\label{Fig: PCC DER feedforward}
\vspace{-0.3cm}
\end{figure*}

\textit{Experiment 2: Feedforward and Feedback Comparison.}
The second experiment evaluates the effectiveness of the proposed DER-based feedback controller in reducing steady-state configuration error. Two control strategies are compared: the feedforward-only controller defined in Eq.~\ref{Eq: calibrated u_ff}, and the combined feedforward-plus-feedback controller defined in Eq.~\ref{Eq: gravity controller},
\[
\boldsymbol{u}
=
\boldsymbol{u}_{\mathrm{ff}}
+
\boldsymbol{u}_{\mathrm{fb}}.
\]
Both controllers are evaluated at the same four setpoints, with five repeated trials for each controller and setpoint. The corresponding closed-loop control architecture is illustrated in Fig.~\ref{Fig: experiment setup}(d).

\textit{Evaluation Metric.}
For both experiments, configuration regulation performance is evaluated using the positions of the AprilTags attached to the deformable portion of the robot. Rather than evaluating errors in the high-dimensional DER state space, we use the mean Euclidean position error in task space to quantify the physical configuration accuracy. The error is defined as
\begin{equation}
e(t) =
\frac{1}{4}
\sum_{i=2}^{5}
\left\|
\boldsymbol{r}_i(t)
-
\bar{\boldsymbol{r}}_i
\right\|_2,
\label{Eq: experimental position error}
\end{equation}
where $\boldsymbol{r}_i(t)$ and $\bar{\boldsymbol{r}}_i$ denote the measured and desired positions of the $i$-th AprilTag, respectively. The four AprilTags distributed along the deformable robot body are used to evaluate the overall configuration error.

\textit{Computational Performance:}
To evaluate the computational efficiency of the proposed
DER-based feedforward controller, we measure the computation
time required for force evaluation, construction of the
actuation mapping $B(q)$, computation of the pseudoinverse
$(B(q)\Lambda)^\dagger$, and the overall feedforward input.
The benchmarks are performed in MATLAB R2025a on a computer
equipped with an AMD Ryzen 9 8945HS CPU running Ubuntu
24.04 LTS. Computation times are averaged over controller
iterations for DER models with 14, 22, 34, and 42 nodes.

As shown in Fig.~\ref{fig:computation_time}, the average
feedforward computation time increases with the DER
discretization resolution, with force evaluation accounting
for the majority of the computational cost. Even at the
highest tested resolution ($n_v=42$), the average computation
time is only 4.662 ms, occupying less than 10\% of the
sampling period of the 20 Hz controller.

\begin{table}[h]
\centering
\caption{Comparison of reference pressure inputs and feedforward pressure predictions from the PCC and DER models. All pressures are in hPa.}
\label{tab:feedforward_pressure}
\setlength{\tabcolsep}{4pt}
\renewcommand{\arraystretch}{1.15}
\begin{tabular}{c|rr|rr|rr}
\hline
\multirow{2}{*}{Setpoint}
& \multicolumn{2}{c|}{Reference}
& \multicolumn{2}{c|}{PCC}
& \multicolumn{2}{c}{DER} \\
& $u_1$ & $u_2$
& $u_1$ & $u_2$
& $u_1$ & $u_2$ \\
\hline
1 & -200 & -200 & 108.74 & -225.77 & -183.54 & -213.79 \\
2 &  200 &  200 & 179.28 &   12.62 &   76.92 &  202.48 \\
3 & -200 &  200 &  96.27 &   14.61 & -224.35 &  243.86 \\
4 &  200 & -200 & 192.12 & -212.48 &  114.28 & -234.43 \\
\hline
\end{tabular}
\vspace{-0.2cm}
\end{table}

\begin{figure*}[t]
\centerline{\includegraphics[width=1\linewidth]{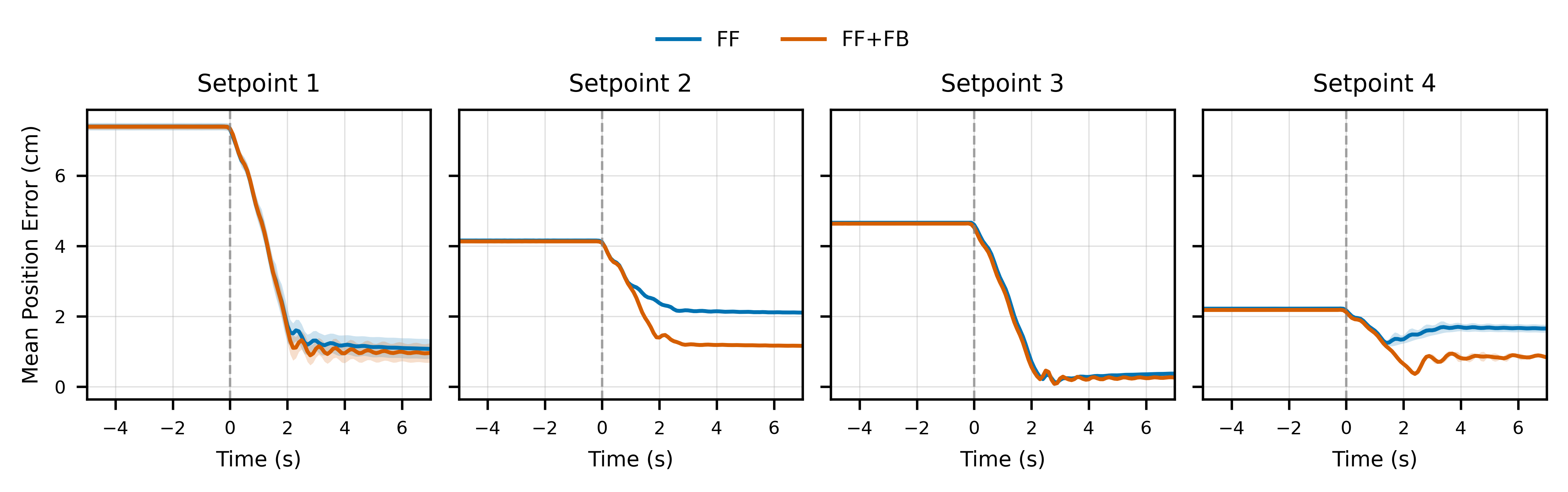}}
\caption{Comparison of configuration regulation performance using feedforward-only (FF, blue) and feedforward-plus-feedback (FF+FB, orange) control across four target configurations. Each subplot shows the mean AprilTag position error over time for the corresponding setpoint, averaged over five repeated trials. The vertical dashed lines indicate the activation of the controllers at \(t=0\) s. Incorporating feedback reduces the steady-state configuration error across all four setpoints, with the largest improvements observed at Setpoints 2 and 4.}
\label{Fig: DER feedback feedforward}
\vspace{-0.3cm}
\end{figure*}

\begin{table*}[t]
\centering
\caption{Comparison of feedforward-only (FF) and feedforward-plus-feedback (FF+FB) control across four setpoints. Pressure inputs are reported in hPa, and steady-state position errors are reported in cm.}
\label{tab:feedback_performance}
\renewcommand{\arraystretch}{1.15}
\setlength{\tabcolsep}{10pt}
\begin{tabular}{c c rr rrr}
\hline
\multirow{2}{*}{Setpoint}
& \multirow{2}{*}{Controller}
& \multicolumn{2}{c}{Pressure (hPa)}
& \multicolumn{3}{c}{Position Error (cm)} \\
\cline{3-7}
& & $u_1$ & $u_2$
& Mean & Std. & Max. \\
\hline
\multirow{2}{*}{1}
& FF    & -188.35 & -204.69 & 0.989 & 0.282 & 1.156 \\
& FF+FB & -191.34 & -203.53 & 0.858 & 0.272 & 0.993 \\
\hline
\multirow{2}{*}{2}
& FF    &   83.95 &  202.78 & 2.072 & 0.017 & 2.103 \\
& FF+FB &  138.22 &  200.27 & 1.115 & 0.024 & 1.156 \\
\hline
\multirow{2}{*}{3}
& FF    & -215.15 &  236.90 & 0.452 & 0.045 & 0.532 \\
& FF+FB & -210.77 &  228.72 & 0.328 & 0.021 & 0.365 \\
\hline
\multirow{2}{*}{4}
& FF    &  116.44 & -226.73 & 1.611 & 0.113 & 1.709 \\
& FF+FB &  156.85 & -221.50 & 0.832 & 0.021 & 0.869 \\
\hline
\end{tabular}
\vspace{-0.2cm}
\end{table*}

\subsection{Model Fidelity: DER vs. PCC}

The experimental configurations and mean position errors for the DER and PCC feedforward controllers are shown in Fig.~\ref{Fig: PCC DER feedforward}. The corresponding feedforward pressure inputs calculated by each model are summarized in Table~\ref{tab:feedforward_pressure}.

As shown in Fig.~\ref{Fig: PCC DER feedforward}, the DER-based feedforward controller successfully reduces the configuration error across all four setpoints. In contrast, the PCC-based controller achieves relatively low errors at Setpoints 2 and 4, but exhibits substantial errors at Setpoints 1 and 3. In particular, Table~\ref{tab:feedforward_pressure} shows that the PCC model predicts pressure inputs with the opposite sign to the reference input for the first segment at Setpoints 1 and 3. This discrepancy may be attributed to gravity-induced nonuniform bending. At these two setpoints, the robot bends against gravity, particularly in the first segment, resulting in configurations that deviate substantially from the PCC geometric assumption. Consequently, the PCC model fails to accurately predict the required actuation inputs. In contrast, Setpoints 2 and 4 produce deformation closer to the PCC geometry, where the PCC-based feedforward controller achieves better configuration regulation. These results highlight the limitations of the PCC assumption under gravity-induced nonuniform deformation and motivate the use of the proposed DER formulation.

\vspace{-0.5mm}
Although the DER-based controller achieves a final mean position error below $1~\text{cm}$ at Setpoints 1 and 3, larger residual errors remain at Setpoints 2 and 4. Comparing the predicted pressure inputs with the reference inputs in Table~\ref{tab:feedforward_pressure}, the discrepancies are primarily associated with the first segment, for which the DER model underestimates the required pressure magnitude. One possible explanation is the assumption of symmetric bending stiffness used in the DER model calibration. Specifically, the model assumes identical bending stiffness for upward and downward deformation, whereas the physical robot may exhibit direction-dependent stiffness. Since the robot is already deformed downward under gravity, further downward bending may introduce self-contact and increase the effective bending stiffness. Such effects are not captured by the current DER formulation and may lead to an underestimation of the required actuation pressure.

\subsection{Configuration Regulation: Feedforward vs. Feedback}

The configuration errors of the feedforward-only (FF) and feedforward-plus-feedback (FF+FB) controllers are compared in Fig.~\ref{Fig: DER feedback feedforward}, with the corresponding pressure inputs and steady-state error statistics summarized in Table~\ref{tab:feedback_performance}.

The proposed feedback controller reduces the mean steady-state configuration error across all four setpoints, achieving errors of approximately $1~\text{cm}$ or less. The improvements are particularly pronounced at Setpoints 2 and 4, where the mean errors decrease by $46.2\%$ and $48.3\%$, respectively. These results demonstrate the effectiveness of the proposed feedback controller in compensating for residual errors from the model-based feedforward input and improving configuration regulation under gravity.

In contrast, the improvements at Setpoints 1 and 3 are relatively small, as the feedforward-only controller already achieves low configuration errors. Nevertheless, nonzero steady-state errors remain after feedback compensation, suggesting limitations arising from model mismatch and the underactuated nature of the system. As shown in Table~\ref{tab:feedback_performance}, the feedback controller introduces larger pressure corrections in the first segment than in the second segment, particularly at Setpoints 2 and 4. This behavior is consistent with the larger proportional feedback gain assigned to the first segment, resulting in stronger feedback compensation for its configuration error.

\section{Conclusion}

This work presented an actuation-aware Discrete Elastic Rod (DER) framework for configuration regulation of underactuated soft robots under external loading. Building upon previous DER formulation, we incorporated external loading into the dynamics while retaining a low-dimensional actuation mapping derived from nominal piecewise constant curvature (PCC) deformation. This formulation allows the robot to exhibit loading-induced nonuniform bending without imposing the PCC geometric constraint. Based on the equilibrium, we further developed a model-based feedforward and feedback controller, with a theoretical analysis establishing local stability under the stated assumptions.

Experimental validation on a two-segment pneumatic soft robot demonstrated the advantages of the proposed framework. In configurations where gravitational deformation substantially violates the PCC assumption, the baseline PCC model exhibited large configuration errors and incorrect feedforward pressure predictions. In contrast, the DER-based feedforward controller achieved mean position errors below $1~\text{cm}$ in these cases. Furthermore, the proposed feedback controller reduced the mean steady-state error across all four tested configurations, with reductions of $46.2\%$ and $48.3\%$ in the two cases with the largest feedforward errors.

Future work will extend the proposed framework to a broader 
range of external loading conditions, including localized 
forces and contact interactions. The explicit representation 
of external loads within the DER dynamics opens up opportunities 
for applications such as grasping and sensorless external load 
estimation. Another promising direction is to extend the 
proposed modeling and control framework to three-dimensional 
deformation.

To the best of our knowledge, this work presents the first 
feedback controller with provable stability guarantees for 
soft robot configuration regulation based on DER dynamics. 
By bridging high-dimensional elastic rod dynamics and 
low-dimensional actuation, the proposed framework provides 
a foundation for modeling and controlling underactuated soft 
robots subject to external loading.

\bibliographystyle{IEEEtran}
\bibliography{references}

\end{document}